\documentclass[letterpaper, 10 pt, conference]{ieeeconf}  

\IEEEoverridecommandlockouts                              

\usepackage{amsmath} 
\usepackage{amssymb}  

\usepackage{graphicx}
\usepackage{capt-of}
\usepackage{booktabs}
\usepackage{balance}
\usepackage{xcolor}
\usepackage[hidelinks,implicit=false]{hyperref}
\newcommand{\GEARprojectURL}{https://yohanabeysinghe.github.io/GEAR-Nav/}

\newif\ifincludesupplementary
\includesupplementarytrue

\makeatletter
\newcommand{\ablationtablecaption}[2]{%
  \let\@IEEEtablestring\relax
  \def\fnum@table{Table~\thetable}%
  \captionof{table}[#1]{\textbf{#1.} #2}%
}
\g@addto@macro\normalsize{%
  \setlength{\abovedisplayskip}{6pt plus 2pt minus 2pt}%
  \setlength{\belowdisplayskip}{6pt plus 2pt minus 2pt}%
  \setlength{\abovedisplayshortskip}{0pt plus 1pt}%
  \setlength{\belowdisplayshortskip}{4pt plus 1pt minus 1pt}%
}
\renewcommand{\@IEEEauthorblockconfadjspace}{-1.4em}
\makeatother

\title{\LARGE \bf
GEAR-Nav: Geometric Energy-Guided Aggregation and Refinement for Vision-Language Navigation
}

\author{%
  \authorblockN{Yohan Abeysinghe, Gershom Seneviratne, Jianyu An, and Dinesh Manocha}
  \authorblockA{University of Maryland,\enspace College Park}}
\IEEEaftertitletext{\vspace{-15pt}}

\begin{document}

\maketitle
\thispagestyle{empty}
\pagestyle{empty}

\setlength{\skip\footins}{7pt}
\begingroup
  \renewcommand{\thefootnote}{}
  \sbox{0}{g}
  \enlargethispage{\dimexpr\skip\footins+\footnotesep+\dp0\relax}
  \footnotetext{For videos and code, see
    \href{\GEARprojectURL}{\textcolor[HTML]{12588E}{\GEARprojectURL}}.}
\endgroup

\begin{abstract}

Vision-Language-Action (VLA) models for goal-conditioned navigation rely heavily on robot demonstrations, which are costly to collect and provide limited coverage of dense clutter.
In-the-wild egocentric videos offer a scalable source of diverse navigation data, but lack action annotations and goal-conditioned trajectory labels.
We introduce GEAR-Nav (GEAR), which adapts a pretrained VLA for navigation using these videos without robot demonstrations or planner-generated target paths.
Offline 3D reconstruction and metric goal localization define an analytic training energy for collision avoidance, clearance, goal reaching, progress, and motion smoothness.
For each candidate path, the training oracle differentiates the energy with respect to the waypoints and uses a line search to select the correction step.
The action head learns these waypoint updates and applies them repeatedly to refine a sampled initial path.
An iterative dataset aggregation procedure collects geometric supervision at model-induced intermediate paths, expanding training coverage throughout trajectory generation.
Across rounds, the image and goal stay fixed while the path changes, and each new set of correction targets is aggregated alongside earlier examples.
GEAR distills spatial reasoning from geometric objectives into the action head, enabling deployment from RGB observations and navigation goals without scene reconstruction, distance maps, or energy supervision at inference.
Across 300 frame--goal pairs from held-out videos, 14 refinement steps reduce median endpoint distance to the goal from 8.87 to 1.26 m.
Despite training without target trajectories, GEAR achieves 89.0\% goal-reaching success in NVIDIA Isaac Sim and 86.7\% success without contact or safety intervention in real-world trials.
These results approach VEGA's corresponding success rates of 96.7\% and 90.0\%, while avoiding the computational cost of generating reference trajectories to generate training labels.
On collision-free trials, GEAR's mean minimum obstacle clearance exceeds VEGA's by an average of 6.7\,cm across the three real-world scenarios.
\end{abstract}

\suppressfloats[t]
\begin{figure}[t]
  \vspace*{6pt}
  \centering
  \includegraphics[trim=0bp 0bp 0bp 47bp,clip,width=\columnwidth]{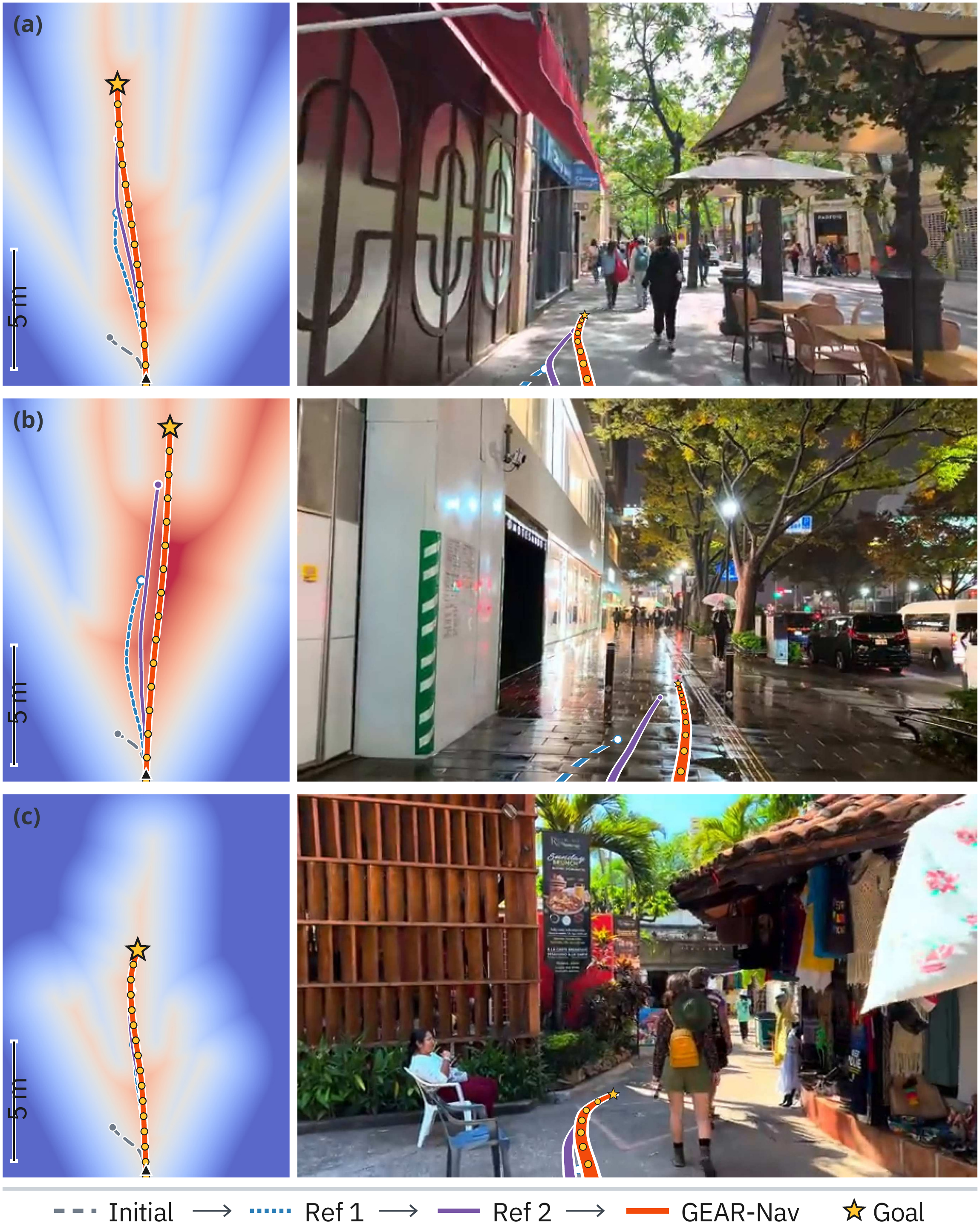}
  \vspace{-20pt}
  \caption[GEAR learned trajectory refinement]{
    \textbf{Learning to refine paths from geometric energy.}
    GEAR learns a trajectory-correction field from energy based supervision,
    then repeatedly refines a candidate path using the image, goal, and current path.
    The left column shows paths on the Euclidean signed distance field (ESDF).
    The right column projects the same paths into the camera view.
  }
  \label{fig:teaser}

\end{figure}

\section{INTRODUCTION}
\label{sec:introduction}

Vision-Language-Action (VLA) models offer a promising foundation for robot navigation by combining visual perception, instruction reasoning, and action generation~\cite{seneviratne2026vegalearningnavigationvlas, hirose2025omnivlaomnimodalvisionlanguageactionmodel,cheng2025navilaleggedrobotvisionlanguageaction}.
Successful deployment in everyday environments however, requires these policies to navigate through dense clutter, avoid static and dynamic obstacles, and maintain clearance in confined spaces while progressing toward a goal.
Learning such behavior requires training data that adequately captures these challenging obstacle interactions.
However, existing robot navigation datasets provide limited coverage of challenging interactions in dense, close-range clutter.
This limits the supervision available for learning obstacle avoidance in these settings, even when demonstrations support effective goal-directed navigation.
Collecting additional robot demonstrations to cover these underrepresented situations is costly, motivating alternative sources of training data and supervision for obstacle-aware navigation.

In-the-wild egocentric videos offer a scalable source of navigation data.
Walking tours and other first-person recordings capture diverse indoor and outdoor environments, including cluttered spaces, close-range obstacles, and encounters with pedestrians, without dedicated robot data collection.
However, these videos lack robot action annotations and explicit supervision for navigating toward specified goals.
Existing approaches bridge this gap by recovering motion from video~\cite{liu2025citywalkerlearningembodiedurban}, obtaining trajectory labels from pretrained navigation policies~\cite{hirose2024lelanlearninglanguageconditionednavigation}, or generating obstacle-aware reference paths from reconstructed geometry~\cite{seneviratne2026vegalearningnavigationvlas}.
These approaches use observed, predicted, or planned trajectories as training targets.
However, geometric energy gradients from reconstructed scenes can directly supervise local waypoint updates, teaching the action head to guide candidate paths around obstacles and toward the goal.
This raises the question: \emph{can geometric objectives supervise a navigation VLA to generate obstacle-aware, goal-conditioned trajectories without demonstrated or planner-generated target paths?}

We introduce \textbf{GEAR-Nav} (GEAR), \emph{\textbf{G}eometric \textbf{E}nergy-guided \textbf{A}ggregation and \textbf{R}efinement for Vision-Language \textbf{Nav}igation}, which trains a VLA action head from egocentric video without robot action annotations or planner-generated reference trajectories.
We use VEGA's offline 3D reconstruction pipeline~\cite{seneviratne2026vegalearningnavigationvlas} and its camera-to-robot transform to build a local visibility-aware Euclidean signed distance field (ESDF) and express detected object goals in metric ground-plane coordinates.
The field and goal coordinates define the energy whose gradients supervise waypoint corrections.
Given an image, a goal, and a sampled initial path, the action head repeatedly updates the waypoints (Fig.~\ref{fig:teaser}).
This distills obstacle-aware, goal-directed trajectory generation into the action head, enabling deployment without scene reconstruction, ESDF queries, or analytic energy evaluations.

GEAR generates a trajectory by repeatedly updating the waypoints of an initial candidate path. 
At each step, the action head uses the current path, observation, and goal to predict a waypoint correction. 
The revised path then becomes the input to the next step. 
Training on initial candidates alone leaves these intermediate paths without direct supervision. 
GEAR broadens the coverage of geometric supervision by collecting intermediate paths produced by the current model, computing local energy descent directions for them, and aggregating these examples to the training set across rounds.

Our main contributions are threefold:

\begin{itemize}
    \item \textbf{Geometric energy-supervised VLA training:}
    We train a navigation VLA action head to predict waypoint corrections from geometric supervision without robot action annotations or planner-generated trajectories.

    \item \textbf{Iterative trajectory-space aggregation:}
    Starting from sampled initial paths, we apply the current action head to progressively move paths toward lower-energy solutions.
    We compute geometric correction targets at the resulting intermediate paths, add these examples to the training set, and repeat training and collection to expand coverage along the trajectory-generation process.
    
    \item \textbf{Simulated and real-world navigation.}
    Despite training without reference trajectories, GEAR reaches the goal in 89.0\% of 300 Isaac Sim trials, compared with 96.7\% for VEGA.
    On a Ghost Vision~60, GEAR reaches the goal without contact or safety intervention in 86.7\% of 60 trials, compared with 90.0\% for VEGA.
    On collision-free runs, GEAR achieves greater mean minimum obstacle clearance than VEGA in all three real-world scenarios, by 6.7\,cm on average.
\end{itemize}

\section{RELATED WORK}
\label{sec:related_work}

\begin{figure*}[!t]
    \vspace*{1.0\baselineskip}
    \centering
    \includegraphics[width=\textwidth]{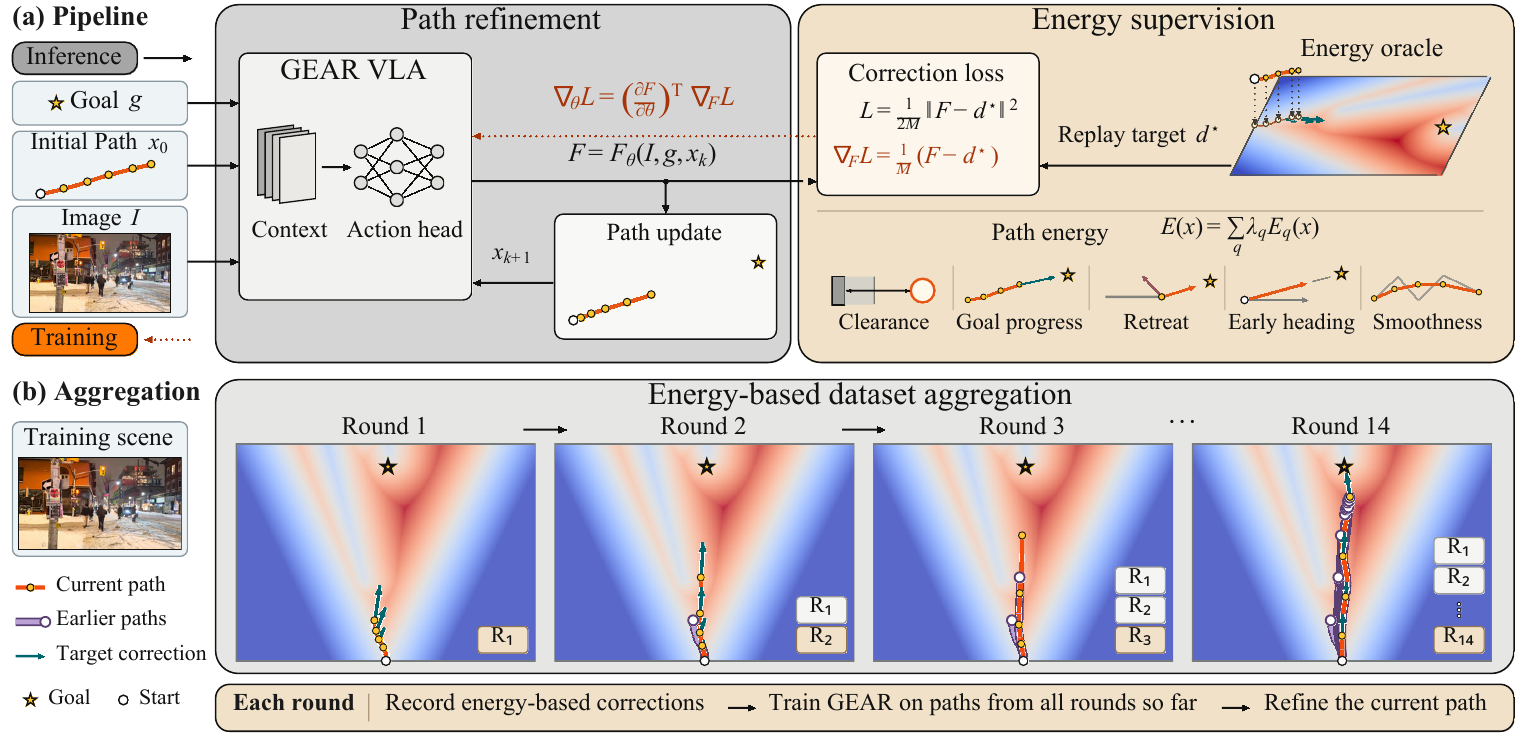}
    \vspace{-20pt}
    \caption{\textbf{Learning a waypoint correction from scene geometry.}
    (a) Given an image, a goal, and a candidate path, GEAR predicts a correction
    and feeds the updated waypoints back to the action head. During training,
    the energy supervision supplies a local correction target using the correction loss.
    (b) The scene and goal stay fixed across rounds. Teal arrows show
    oracle targets at the current path (orange). Each $R_i$ stores the
    examples labeled in round $i$. The model trains on $R_1\cup\cdots\cup R_i$,
    including earlier paths (purple), before advancing the current path.}
    \label{fig:pipeline}
\end{figure*}

\subsection{Navigation VLAs and Learning from Video}

Navigation VLAs connect vision-language reasoning with embodied control, enabling robots to interpret their surroundings and generate actions conditioned on navigation goals.
NaVILA~\cite{cheng2025navilaleggedrobotvisionlanguageaction} uses a hierarchical architecture in which a VLA generates intermediate spatial commands for a visual locomotion policy.
OmniVLA~\cite{hirose2025omnivlaomnimodalvisionlanguageactionmodel} supports language, image, and spatial goals, including their combinations.
These approaches establish useful interfaces for goal-conditioned navigation.
Egocentric video supports navigation learning through several forms of supervision.
Kumar et al.~\cite{kumar2019learningnavigationsubroutinesegocentric} train an inverse model on random agent interactions to infer action labels for egocentric videos.
ImagiNav~\cite{chen2026imaginavscalableembodiednavigation} generates future video and extracts executable trajectories through geometric inverse dynamics.
ScaleNav~\cite{yang2026scalenavscalableinternetvideo} combines action-free video pretraining with action alignment using labeled simulated data.
CityWalker~\cite{liu2025citywalkerlearningembodiedurban} extracts motion supervision from web-scale walking and driving videos using visual odometry.
LeLaN~\cite{hirose2024lelanlearninglanguageconditionednavigation} combines semantic goal annotation and goal-reaching objectives with trajectory-based distillation from a pretrained navigation model to teach obstacle avoidance. 
VEGA~\cite{seneviratne2026vegalearningnavigationvlas} reconstructs local geometry and generates obstacle-aware reference trajectories toward multimodal goals to supervise a flow-matching navigation VLA.
GEAR uses VEGA's reconstructed distance fields and metric goal coordinates to supervise waypoint corrections. Even when the policy receives a language goal or an image crop, the training oracle uses the robot-frame coordinates.

\subsection{Cost-Supervised Planning}

Trajectory optimization methods such as CHOMP~\cite{chomp} improve paths using geometric gradients and smoothness objectives. 
Their update rules provide a classical foundation for iterative trajectory refinement, but require access to the planning objective when solving a new problem.
Learning-based approaches can transfer these objectives into a policy. For example, iPlanner~\cite{Yang_2023} trains a navigation network through differentiable planning costs without labeled trajectories, while ViPlanner~\cite{roth2024viplannervisualsemanticimperative} extends imperative learning to geometric and semantic traversability.
YOPO~\cite{yopo} learns polynomial trajectory offsets and scores using numerical planning-cost gradients.
SOMTP~\cite{Liu_2024} learns constrained MPC solutions using differentiable corrections and guide-policy constraints, with correction also applied at test time.
The learned optimizer of Andrychowicz et al.~\cite{andrychowicz2016learninglearngradientdescent} also predicts updates, using objective gradients as inputs.
While iPlanner and ViPlanner train by minimizing trajectory costs, GEAR regresses energy-derived correction targets for a candidate path.
Unlike these methosd, GEAR predicts corrections from the image, goal, and current path, with analytic gradients used only to construct training targets.

\subsection{Generative Trajectory Models}

Diffusion Policy~\cite{chi2024diffusionpolicyvisuomotorpolicy} and $\pi_0$~\cite{black2026pi0visionlanguageactionflowmodel} generate robot action sequences by iteratively transforming noise conditioned on visual observations.
$\pi_0$ uses flow matching~\cite{lipman2023flowmatchinggenerativemodeling}, a framework for learning generative vector fields.
These robot policies learn action distributions from demonstration data.
Motion Planning Diffusion (MPD)~\cite{carvalho2024motionplanningdiffusionlearning} uses gradients of planning costs during denoising, while NavCMPO~\cite{an2026navcmpocriticguidedmeanflowpolicy} uses gradients of a learned critic to refine navigation trajectories.
Both use gradient guidance during inference.
GEAR transfers geometric guidance into the learned update field during training, so refinement requires no energy evaluations or analytic gradients at deployment.

\subsection{Dataset Aggregation and Planner Distillation}

Dataset aggregation addresses the mismatch between the states represented in a training dataset and those encountered by a learned policy.
DAgger~\cite{ross2011reductionimitationlearningstructured} queries expert actions at states visited by the learner and adds these examples to subsequent training rounds, allowing supervision to follow the learner's changing behavior.
This principle also supports planner distillation, where a learned policy is trained to reproduce the outputs of an optimization-based planner.
Deep-PANTHER~\cite{tordesillas2023deeppantherlearningbasedperceptionawaretrajectory} and NavOL~\cite{wei2026navolnavigationpolicyonline} use planner supervision to train trajectory-generating policies with aggregation. GEAR aggregates intermediate candidate paths for a fixed observation and goal.
Its oracle supplies local waypoint corrections from geometric energy gradients, extending aggregation to iterative path refinement without planner-generated target trajectories.

\section{BACKGROUND}
\label{sec:background}

\subsection{Goal-Conditioned Navigation VLAs}
\label{sec:bg_vla}

Given an RGB observation $I$ and a navigation goal $g$, a VLA models a distribution $\pi_\theta(x\mid I,g)$ over local trajectories~\cite{intelligence2025pi05visionlanguageactionmodelopenworld,hirose2025omnivlaomnimodalvisionlanguageactionmodel}.
The goal may be a language instruction, an image region, or a coordinate in the robot's local frame.
We represent each trajectory as a sequence of planar waypoints:
\begin{equation}
    x = (p_0,\ldots,p_{H-1}) \in \mathbb{R}^{H\times 2},
    \qquad p_0 = (0,0),
\end{equation}
where $H$ is the number of waypoints and each $p_i$ is relative to the robot's current pose.

Here, \emph{action-free} describes navigation training without demonstrated robot actions or optimized reference trajectories.
The pretrained VLA may have been trained using robot-action data.

\subsection{Geometric Energy and Local Refinement}
\label{sec:bg_energy}

A local Euclidean signed distance field (ESDF) $\Phi$ assigns signed
distances to positions in the navigation plane. Let $F$ be the set of
observed-free cell centers, where $\Phi$ is positive. At each occupied
or unobserved cell center $q$, we store the negative distance to the
nearest observed-free center, $\Phi(q)=-\min_{f\in F}\|q-f\|_2$.
The path and field determine a trajectory energy
$E(x;y,\Phi)$, where $y$ is the metric annotation associated with goal $g$.
For language or image goals, $y$ provides geometric supervision during
training and is supplied to the policy only when coordinate conditioning is active.

Where the energy is differentiable and its gradient is nonzero,
$-\nabla_x E(x;y,\Phi)$ gives an unconstrained local descent
direction. A projected gradient step takes the form
\begin{equation}
    x^{+}
    = \Pi_{\mathcal{K}}\!\left(
        x-\alpha\nabla_x E(x;y,\Phi)
      \right),
\end{equation}
where $\alpha>0$ is a step size and $\Pi_{\mathcal{K}}$ enforces
the chosen waypoint constraints, including the fixed origin.

\subsection{Dataset Aggregation for Sequential Prediction}
\label{sec:bg_aggregation}

DAgger collects expert labels at states visited by the learner and trains
on their union with earlier data~\cite{ross2011reductionimitationlearningstructured}.
In trajectory refinement, the state is the current candidate path, while
the observation and goal remain fixed. Aggregation therefore provides
supervision over the sequence of candidate paths encountered during generation.

\pagebreak
\begingroup
\addtolength{\topskip}{3bp}
\section{METHODOLOGY}
\label{sec:method}

\subsection{Problem Definition}
\label{sec:conditions}
\label{sec:field}

Let $\mathcal Q\subseteq\mathbb R^2$ denote the robot's ground-plane
workspace and $\mathcal Q_{\rm obs}\subseteq\mathcal Q$ its occupied region.
At time $t$, the robot observes an RGB frame $I_t$ and receives a goal
$g_t$. It seeks a local path that advances toward the goal while keeping
its footprint clear of $\mathcal Q_{\rm obs}$ along every segment.
Each candidate path has $H$ waypoints and $n=H-1$ segments. The index $k$
in $x_k$ counts refinements for the same observation.

\vspace{3pt}

Each training frame--goal pair has a local ESDF $\Phi$~\cite{seneviratne2026vegalearningnavigationvlas}.
Ray tracing a ground-aligned metric point map identifies observed free space.
For a detected object, we apply the ESDF's camera-to-robot transform to
its 3D position and take the ground-plane coordinates as the target $y$.
For a goal sampled in free space, $y$ is the sampled coordinate. The oracle
labels paths using $y$ and $\Phi$ without a demonstrated or planned trajectory.
The policy receives the language description, image crop, or explicit waypoint.
Only the waypoint input supplies $y$.

\vspace{3pt}

In training and deployment, each plan starts with a short path $x_0$
whose first segment points forward. We independently sample its length
$\ell\sim\mathcal U[\ell_{\min},\ell_{\max}]$ and final heading
$\beta\sim\mathcal U[-\beta_{\max},\beta_{\max}]$. Segment $j$, for
$j=1,\ldots,n$, has length $\ell/n$ and heading $(j-1)\beta/(n-1)$
relative to the forward axis. Section~\ref{sec:experimental_setup} gives the parameter values.

\vspace{3pt}

Given the frame $I$, goal $g$, and current path $x$, the action head
$F_\theta(I,g,x)$ predicts a 2D correction for each waypoint
(Fig.~\ref{fig:pipeline}(a)). The updated path becomes its input for
the next refinement. We adapt the pretrained $\pi_{0.5}$ VLA~\cite{intelligence2025pi05visionlanguageactionmodelopenworld}.
SigLIP encodes the frame and any goal crop. The language backbone encodes
tokenized descriptions, and a two-layer MLP embeds waypoint goals in the
robot frame. During training, the oracle differentiates the geometric
energy at the current path to obtain the target correction (Sec.~\ref{sec:oracle}).
We train the goal MLP, waypoint
input and output projections, and time-conditioning MLP. SigLIP, the
language backbone, and the action-expert
transformer stay frozen. Model time is fixed across refinement steps.

\subsection{Geometric Energy and Correction Targets}
\label{sec:energy}
\label{sec:oracle}

Two paths can end equally close to the goal while only one clears an
intervening obstacle. We therefore score segment clearance and waypoint
progress alongside retreat, early heading, and smoothness. The energy $E(x;y,\Phi)$ is
\begin{equation}
    E = \sum_{q\in\mathcal C}\lambda_q E_q,
    \qquad \mathcal C=\{\mathrm{clr,goal,ret,head,sm}\}.
    \label{eq:gear_energy}
\end{equation}

We choose the weights $\lambda_q$ heuristically to balance terms of different
scales and hold them fixed throughout aggregation and continuation.

\vspace{3pt}

\textbf{Footprint clearance.} We seek at least a distance $R$ between
the robot center and the boundary of observed free space. Occupied and
unobserved cells are unsafe. Let $B$ be the rectangle spanned by
the ESDF cell centers. Samples outside $B$ are
unsupported. At exterior grid points $q$, we set
$\Phi(q)=\min(0,\Phi(b))-\|q-b\|_2$, where $b$ is the nearest point in $B$.
We use the grid penalties
$P(q)=[\max(0,R-\Phi(q))]^2$ as cubic B-spline coefficients to obtain
a smooth penalty field $\widetilde P$. With $m$ equally spaced samples per
segment, the path cost averages the penalty over all $nm$ positions $s_i(x)$,
\begin{equation}
    E_{\rm clr}(x)=\frac{1}{nm}\sum_{i=1}^{nm}\widetilde P(s_i(x)).
    \label{eq:gear_clearance}
\end{equation}

The oracle differentiates the spline penalty through each
sample position to the adjacent waypoints.

\vspace{3pt}

\textbf{Goal progress and retreat.} We clip the forward and lateral
coordinates of $y$ independently to their respective bounds. Let $D_j$ be
the smoothed Euclidean distance from $p_j$ to the clipped goal $\bar y$. The total progress target is
$P=D_0$. At waypoint $j$, the target is $u_jP$ and the achieved progress
is $D_0-D_j$, where $u_j=j/n$. With a minimum normalization distance
$S_{\min}$, we set $S=\max(P,S_{\min})$ and obtain
\begin{align}
    E_{\rm goal} &=
        \sum_{j=1}^{n} u_j
        \left(\frac{[u_jP-(D_0-D_j)]_+}{S}\right)^2,
        \label{eq:gear_goal} \\
    E_{\rm ret} &=
        \frac{1}{n L^2}\sum_{j=1}^{n}[D_j-D_{j-1}]_+^2 .
    \label{eq:gear_retreat}
\end{align}

The goal cost penalizes progress below the target, with later waypoints
weighted more heavily. The retreat cost penalizes increases in distance
between consecutive waypoints, using the reference length $L$ for normalization.

\vspace{3pt}

\textbf{Early heading.} The cutoff $d_{\rm head}\,\mathrm{}$ is measured
along the robot's forward axis. The set $\mathcal I_{\rm head}$ contains each
segment index $j$ for which both endpoints are finite and the starting waypoint
satisfies $(p_{j-1})_x\leq d_{\rm head}$. We average the heading penalty over
these $|\mathcal I_{\rm head}|$ segments, comparing each heading to the direction
from its start to the clipped goal $\bar y$. With smoothing length $\epsilon$
and $u(v)=v/\sqrt{\|v\|_2^2+\epsilon^2}$, the cost is
\begin{equation}
 E_{\rm head}(x)=\frac{\sum_{j\in\mathcal I_{\rm head}}
 [1-u(p_j-p_{j-1})^\top u(\bar y-p_{j-1})]}{\max(1,|\mathcal I_{\rm head}|)} .
 \label{eq:gear_heading}
\end{equation}

\vspace{3pt}

\textbf{Smoothness.} To discourage abrupt changes in the path, we penalize
changes in displacement between consecutive segments using the normalized
mean squared difference
\begin{equation}
    E_{\rm sm}=\frac{1}{(n-1)L^2}\sum_{j=1}^{n-1}
        \left\|p_{j+1}-2p_j+p_{j-1}\right\|_2^2 .
    \label{eq:gear_motion_cost}
\end{equation}

Equally spaced waypoints on a straight path incur zero smoothness cost.
A turn incurs a cost even when the adjacent segments have equal length.

\vspace{3pt}

\textbf{Waypoint update.} Let $\rho(d)$ be the root mean square (RMS) of
the correction $d$ over its $M=2n$ movable coordinates. We fix $d_0=0$
and cap the field at unit RMS with $\hat d=d/\max(1,\rho(d))$.
During training and inference, updates are smaller near the start, where tracking begins.
With step fraction $\alpha$, $A=\operatorname{diag}(0,a_1,\ldots,a_n)$,
and multipliers increasing from $a_{\min}$ to $a_{\max}$, we use
\begin{align}
    a_j &=a_{\min}+(a_{\max}-a_{\min})\frac{j-1}{n-1},
    \label{eq:gear_step_schedule}\\
    T(x,d,\alpha)&=\Pi_0\!\left(x+\alpha A\hat d\right).
    \label{eq:gear_update}
\end{align}
The projection $\Pi_0$ keeps the origin fixed.

\vspace{3pt}

\textbf{Oracle target.} The oracle differentiates the energy with
$\mathcal I_{\rm head}$ fixed at the current path. For the resulting gradient $G$,
we take $v=-G/\rho(G)$ if $\rho(G)>\tau_G$ and $v=0$ otherwise,
where $\tau_G$ is the gradient threshold.
For each trial $T(x,v,\alpha)$, the oracle recomputes $\mathcal I_{\rm head}$
and evaluates the full energy, including changes as segments cross $d_{\rm head}$.
For $r=0,\ldots,J$, we test $\alpha_r=\alpha_0\gamma^r$ with $0<\gamma<1$.
We take $\alpha$ as the first fraction giving a finite trial with
$E(T(x,v,\alpha_r))\leq E(x)+\tau_E$, where $\tau_E$ is the energy
tolerance. If all trials fail, $\alpha=0$.
The action head learns $d^\star=\alpha v$. Applying $T(x,d^\star,1)$
moves each $p_j$ by $a_jd^\star_j$ and keeps the origin fixed.

\subsection{Trajectory Aggregation and Inference}
\label{sec:aggregation}
\label{sec:inference}

For each of $N$ fixed image--goal pairs, we sample an initial path
$x_{c,0}$ (Fig.~\ref{fig:pipeline}(b)). In round $i$, the oracle labels
$x_{c,i-1}$ with $d^\star_{c,i}$. The model trains on all labels collected
so far and proposes an update. The oracle tests step sizes along that
direction (Sec.~\ref{sec:oracle}). The accepted step gives $x_{c,i}$.
If none is accepted, $x_{c,i}=x_{c,i-1}$. We aggregate the labeled paths
across rounds~\cite{ross2011reductionimitationlearningstructured},
\begin{align}
    R_i &= \{(I_c,g_c,x_{c,i-1},d^\star_{c,i})\}_{c=1}^{N},
    \label{eq:gear_round}\\
    \mathcal D_i &= \bigcup_{r=1}^{i} R_r
        = R_1\cup\cdots\cup R_i .
    \label{eq:gear_replay}
\end{align}

We retain a separate label for each round and condition, including paths
that carry over. At each optimizer step we sample a round uniformly, then sample a batch
of conditions uniformly from that round. For each entry
$(I,g,x,d^\star)$, write $F_j=F_{\theta,j}(I,g,x)$. The resulting
training objective is
\begin{equation}
    \mathcal L_i(\theta)=\frac{1}{2M}\,\mathbb E_{\mathcal D_i}
        \!\left[\sum_{j=1}^{n}\left\|F_j-d^\star_j\right\|_2^2\right].
    \label{eq:gear_field_loss}
\end{equation}

We continue training from a selected aggregation checkpoint on previously
unused frame--goal pairs. Let $K$ be the number of aggregation rounds at
that checkpoint. Within each shuffled block of $K$ batches, we use each
refinement depth $k\in\{0,\ldots,K-1\}$ once.
The model first applies the sampled number of updates without an energy
test. The oracle then labels the resulting paths, and we train the model
on those corrections. Per-condition weights preserve the mix of
object goals and sampled goals used during aggregation.

At deployment, given frame $I$ and goal $g$, the policy refines $x_0$ by
\begin{equation}    x_{k+1}=T\!\left(x_k,F_\theta(I,g,x_k),1\right),
    \quad 0\le k<K .
    \label{eq:gear_inference}
\end{equation}

Each update uses the predicted correction without an ESDF query or an
energy test and may increase the energy. After $K$ updates the robot
sends $x_K$ to the waypoint tracker.
\endgroup

\pagebreak
\begingroup
\linespread{.96}\selectfont
\setlength{\textfloatsep}{7pt plus 2pt minus 2pt}
\begin{figure}[!t]
    \centering
    \includegraphics[width=\columnwidth]{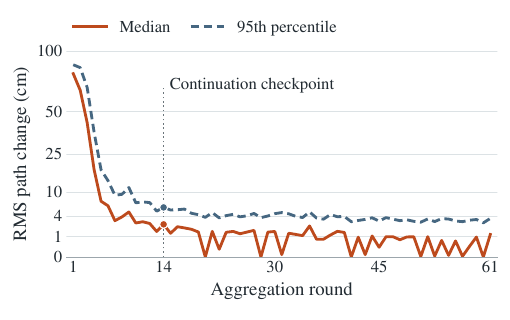}
    \vspace{-26pt}
    \caption{\textbf{Path changes during dataset aggregation.}
    For each training condition, we measure the root-mean-square change in
    future waypoint coordinates after the energy refinement. The dotted
    line marks the checkpoint used for continuation, where the 95th percentile
    was 5.83\,cm. The vertical axis uses square-root spacing to show smaller updates.}
    \label{fig:aggregation_updates}
\end{figure}

\enlargethispage{3bp}
\section{ANALYSIS AND RESULTS}
\label{sec:results}

We evaluate goal reaching and obstacle clearance on a physical quadruped
and in Isaac Sim. On held-out video, we measure how repeated updates
change a single plan. We also examine the effects of the training energy
and of aggregating the intermediate paths.

\subsection{Experimental Setup}
\label{sec:experimental_setup}

\textbf{Path, energy, and oracle settings.}
The spatial bounds below use robot-frame coordinates (forward, lateral).

\smallskip
\begingroup\footnotesize
\setlength{\tabcolsep}{2pt}
\renewcommand{\arraystretch}{1.08}
\noindent\begin{tabular*}{\columnwidth}{@{\extracolsep{\fill}}ll@{}}
\toprule
\textbf{Parameter} & \textbf{Setting} \\
\midrule
Path and sampling & $H=16,\ n=15,\ m=15,\ nm=225$ \\
Initial length and heading & $[2.2,3.0]$ m,\quad $\beta_{\max}=20^\circ$ \\
ESDF grid spacing & $0.02$ m \\
Grid bounds (m) & $[0,25]\times[-10,10]$ \\
Cell-center bounds $B$ (m) & $[0.01,24.99]\times[-9.99,9.99]$ \\
Goal-clipping bounds (m) & $[0.01,24.98]\times[-9.99,9.98]$ \\
$\lambda_q$ (clr, goal, ret, head, sm)
  & $(1,5,10,0.25,0.5)$ \\
Distances $(R,S_{\min},L)$ & $(0.75,0.1,1)$ m \\
Heading $(d_{\rm head},\epsilon)$ & $(2,10^{-3})$ m \\
Waypoint ramp $(a_{\min},a_{\max})$ & $(0.1,1)$ \\
Line search $(\alpha_0,\gamma,J)$ & $(1,0.5,10)$ \\
Thresholds $(\tau_G,\tau_E)$ & $(10^{-4},10^{-6})$ \\
\bottomrule
\end{tabular*}\par\endgroup\smallskip

\suppressfloats[t]
\begin{table}[t]
\vspace*{9bp}
\centering
\footnotesize
\setlength{\tabcolsep}{2pt}
\renewcommand{\arraystretch}{1.19}
\refstepcounter{table}\label{tab:real_world}
\addcontentsline{lot}{table}{\protect\numberline{\thetable}Real-world navigation}
\begin{tabular*}{\columnwidth}{@{\extracolsep{\fill}}lccc@{\hspace{7pt}}ccc@{\hspace{7pt}}ccc@{}}
\toprule
\textbf{Table~\thetable. Real world} & \multicolumn{3}{c}{\textbf{Scenario 1}}
& \multicolumn{3}{c}{\textbf{Scenario 2}}
& \multicolumn{3}{c}{\textbf{Scenario 3}} \\
\cmidrule(lr){2-4}\cmidrule(lr){5-7}\cmidrule(lr){8-10}
\textbf{Method}
& $S\uparrow$ & $C\downarrow$ & $Cl\uparrow$
& $S\uparrow$ & $C\downarrow$ & $Cl\uparrow$
& $S\uparrow$ & $C\downarrow$ & $Cl\uparrow$ \\
\midrule
OmniVLA
& 0.15 & 0.85 & 0.35
& 0.00 & 0.65 & 0.32
& 0.00 & 0.50 & 0.44 \\
TIC-VLA
& 0.00 & 1.00 & N/A
& 0.10 & 0.85 & 0.37
& 0.00 & 1.00 & N/A \\
NaVILA
& 0.00 & 1.00 & N/A
& 0.00 & 0.80 & 0.35
& 0.00 & 0.45 & 0.31 \\
VEGA
& \textbf{0.95} & \textbf{0.05} & 0.93
& 0.75 & 0.25 & 0.56
& \textbf{1.00} & \textbf{0.00} & 0.94 \\
\midrule
\textbf{GEAR-Nav}
& 0.80 & 0.20 & \textbf{0.97}
& \textbf{0.80} & \textbf{0.00} & \textbf{0.61}
& \textbf{1.00} & \textbf{0.00} & \textbf{1.05}\\
\bottomrule
\end{tabular*}
\par\nointerlineskip\medskip
\hbox{\includegraphics[trim=0bp 0bp 0bp 4bp,clip,width=\linewidth]{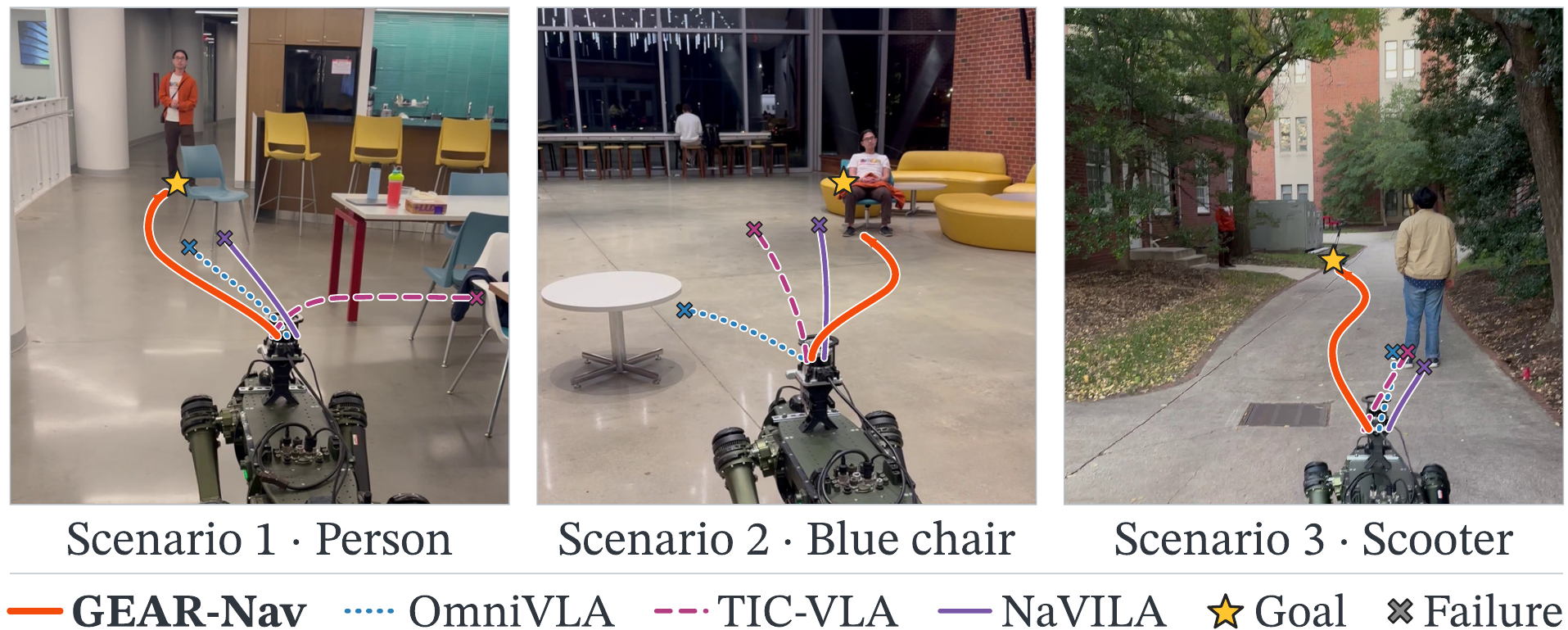}}
\vspace{-6pt}
\captionof{figure}[Real-world navigation scenarios]{\textbf{Real-world navigation scenarios.}
Orange paths show the recorded GEAR-Nav routes to the three goals (stars).
Crosses mark failed runs on the schematic baseline routes.
Table~\ref{tab:real_world} (top) reports results from 20 trials per
method and scenario.
$S$ denotes success rate, $C$ collision rate, and $Cl$ mean minimum
clearance (m) on collision-free trials. N/A indicates that all trials
ended in collision.}
\label{fig:real_world_routes}
\end{table}

\vspace{3pt}
\textbf{Training and checkpoint selection.}
We use $N=1{,}024$ conditions in 64 fixed batches of 16, with 2,500
optimizer steps per aggregation round. Model time is fixed at one.
Median path change fell from 79.3\,cm in round~1 to 2.54\,cm in round~14
(Fig.~\ref{fig:aggregation_updates}). Paths continued to change in later
rounds. Given the smaller updates and our compute budget, we selected
round $K=14$ for continuation. The continuation pool contains 3.41
million frame--goal pairs across 89 training clips. Each block of 14
batches covers depths 0 through 13, and deployment uses 14 updates per plan.

\vspace{3pt}
\textbf{Robot and compute.}
The Ghost Robotics Vision~60 quadruped uses a forward RGB camera and
odometry. We give GEAR-Nav a language command in Scenario~1, a waypoint
in the robot frame in Scenario~2, and a goal image crop in Scenario~3.
Because each scene uses one modality, these trials do not isolate the
effect of goal modality. In all three scenes, we use the 57,500-step
checkpoint to refine the path for the tracker
(Sec.~\ref{sec:inference}).
The aggregation run used four NVIDIA RTX A6000 GPUs. Training continued
on eight NVIDIA RTX A5000 GPUs.

\endgroup
\medskip
\begingroup\clubpenalty=10000
\textbf{Baselines.}
We compare GEAR-Nav with
OmniVLA~\cite{hirose2025omnivlaomnimodalvisionlanguageactionmodel}, TIC-VLA~\cite{huang2026ticvlathinkincontrolvisionlanguageactionmodel}, NaVILA~\cite{cheng2025navilaleggedrobotvisionlanguageaction}, and VEGA~\cite{seneviratne2026vegalearningnavigationvlas}.
Within each hardware scenario, we specify the same target through each
policy's supported goal interface. All policies use a common waypoint
tracker and can replan from new observations. The tracker adds no
obstacle avoidance. We convert NaVILA's high-level commands to local
waypoints for execution through the same tracker.\par
\endgroup

\vspace{8pt}
\textbf{Metrics.}
Success rate ($S$) is the fraction of trials that reach the goal. Table~\ref{tab:real_world}
requires the robot to finish within $0.5\,\mathrm{m}$ of the target
without contact or safety intervention. Collision rate ($C$) is the
fraction of trials with a collision, counting safety interventions as
collisions on the physical robot. Clearance ($Cl$) is the minimum obstacle
distance along each collision-free trajectory, averaged over those
trajectories and reported in meters. Bold entries mark the best value
for each metric and scenario, including ties.

\subsection{Real-World Navigation}
\label{sec:real_world}

In Scenarios~1--3, GEAR-Nav succeeds in 16/20, 16/20, and 20/20 trials,
with collision rates of 20\%, 0\%, and 0\%, respectively
(Table~\ref{tab:real_world}).
Figure~\ref{fig:real_world_routes} shows the robot passing a chair to
reach the person in orange, rounding a table toward the blue chair, and
approaching the scooter after a pedestrian passes.

\vspace{5pt}
Across these routes, GEAR-Nav reaches the goal without contact or
intervention in 52 of 60 trials, compared with 54 of 60 for VEGA.
GEAR-Nav records four collisions or interventions, all in Scenario~1.
Its other four unsuccessful trials occur in Scenario~2 and end without
contact or intervention. Across Scenarios~1--3, mean minimum clearance
on collision-free trials is 0.97, 0.61, and 1.05\,m for GEAR-Nav and
0.93, 0.56, and 0.94\,m for the next best baseline VEGA.

\suppressfloats[t]
\begin{table}[t]
\vspace*{9bp}
\centering
\footnotesize
\setlength{\tabcolsep}{2pt}
\renewcommand{\arraystretch}{1.19}
\refstepcounter{table}\label{tab:isaac_sim}
\addcontentsline{lot}{table}{\protect\numberline{\thetable}Navigation benchmark}
\begin{tabular*}{\columnwidth}{@{\extracolsep{\fill}}lccc@{\hspace{7pt}}ccc@{\hspace{7pt}}ccc@{}}
\toprule
\textbf{Table~\thetable. Navigation} & \multicolumn{3}{c}{\textbf{Scenario 1}}
& \multicolumn{3}{c}{\textbf{Scenario 2}}
& \multicolumn{3}{c}{\textbf{Scenario 3}} \\
\cmidrule(lr){2-4}\cmidrule(lr){5-7}\cmidrule(lr){8-10}
\textbf{Method}
& $S\uparrow$ & $C\downarrow$ & $Cl\uparrow$
& $S\uparrow$ & $C\downarrow$ & $Cl\uparrow$
& $S\uparrow$ & $C\downarrow$ & $Cl\uparrow$ \\
\midrule
OmniVLA
& 0.42 & 0.58 & 0.04
& 0.06 & 0.96 & 0.00
& 0.04 & 0.16 & 0.13 \\
TIC-VLA
& 0.18 & 0.50 & 0.45
& \textbf{0.90} & 0.04 & 0.48
& 0.74 & 0.06 & 0.61 \\
NaVILA
& 0.80 & \textbf{0.00} & 0.84
& \textbf{0.90} & \textbf{0.02} & 0.53
& 0.00 & \textbf{0.00} & 1.52 \\
VEGA
& \textbf{1.00} & \textbf{0.00} & 0.85
& \textbf{0.90} & 0.10 & 0.49
& \textbf{1.00} & \textbf{0.00} & 1.06 \\
\midrule
\textbf{GEAR-Nav}
& 0.92 & 0.06 & \textbf{0.89}
& 0.89 & 0.10 & \textbf{0.56}
& 0.86 & 0.12 & \textbf{1.71} \\
\bottomrule
\end{tabular*}
\par\nointerlineskip\medskip
\hbox{\includegraphics[trim=0bp 0bp 0bp 4bp,clip,width=\linewidth]{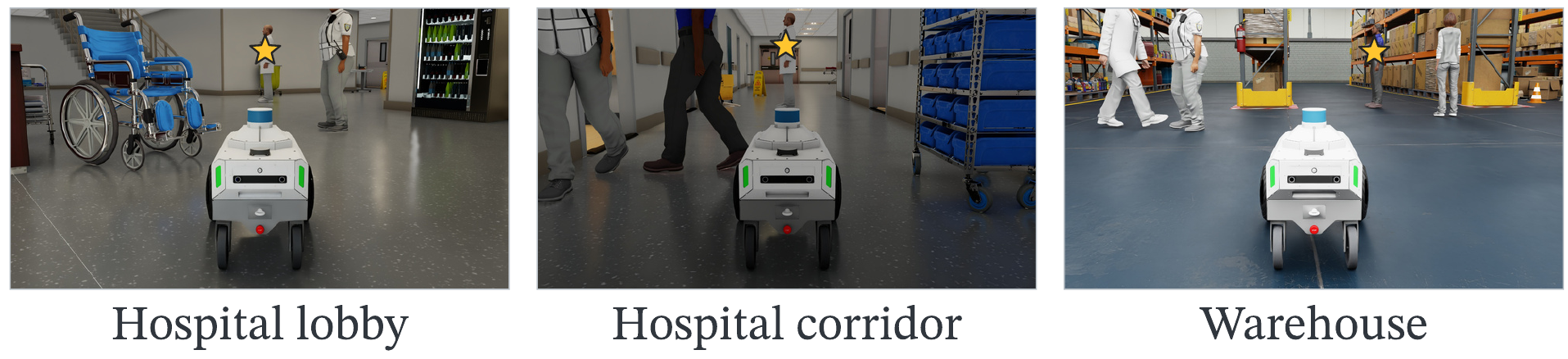}}
\vspace{-6pt}
\captionof{figure}[Isaac Sim navigation scenarios]{\textbf{Isaac Sim navigation scenarios.}
Stars mark the target people in the hospital lobby, hospital corridor,
and warehouse in separate runs with simulator-provided goals.
Table~\ref{tab:isaac_sim} reports goal reaching and collisions separately.
Each scenario includes 100 trials per scenario per method.}
\label{fig:isaac_sim_scenes}
\end{table}

\begin{samepage}
\subsection{Isaac Sim Navigation}
\label{sec:simulation}

Table~\ref{tab:isaac_sim} reports GEAR-Nav goal-reaching rates of 92\%, 89\%,
and 86\% in Scenarios~1--3. Of 300 trials, 267 reached the goal and
246 reached it without collision (82.0\%). Collision-free goal reaches
numbered 87, 80, and 79 of 100 in the lobby, corridor, and warehouse,
respectively.
\par\end{samepage}

\smallskip
Figure~\ref{fig:isaac_sim_scenes} shows a hospital lobby, a hospital
corridor, and a warehouse. In these recordings, the simulator supplies
the target person's coordinates in the robot frame at each policy
request. This isolates path generation around people and furniture from
the task of identifying the intended person.

\smallskip
In the baseline trials, the robot navigates among static obstacles and
moving pedestrians. Pedestrians start walking at different times across
trials, with the same timings used for every baseline.

\smallskip
The baseline results in Table~\ref{tab:isaac_sim} illustrate why
we report clearance alongside goal reaching. In Scenario~3, NaVILA
recorded the largest mean clearance among the four baselines
($1.52\,\mathrm{m}$), yet reached the goal in none of its trials.
TIC-VLA reached the goal in 74\% of trials with a mean clearance of
$0.61\,\mathrm{m}$ on collision-free trials.

\begin{figure*}[!t]
\vspace*{9bp}
\centering
\includegraphics[page=1,width=\textwidth]{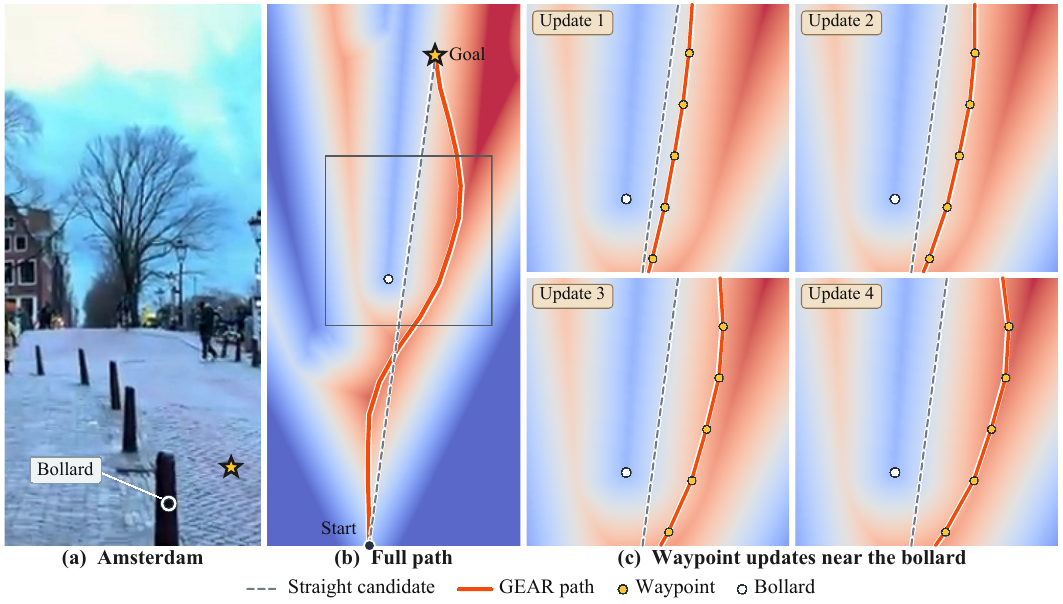}
\vspace{-20pt}
\caption{\textbf{Illustration of a waypoint correction near a bollard.}
(a) An egocentric view of a bollard.
(b) On the recorded clearance map, the orange ``GEAR path'' illustrates a
refinement constructed by applying prescribed lateral offsets to the dashed gray candidate.
(c) Four illustrated updates shift nearby waypoints laterally while
holding the endpoints fixed.
At inference, GEAR starts from a randomly sampled forward path and predicts
updates using the RGB image, goal, and current path. The ESDF is shown only
to visualize footprint clearance.}
\label{fig:qualitative_refinement}
\end{figure*}

\subsection{Refinement on Held-Out Video}
\label{sec:held_out_refinement}

How much closer does one local plan get to its goal while the camera
view stays fixed? We evaluate the 57,500-step checkpoint on 300
frame--goal pairs from eight clips excluded from training. Each goal
is a sampled ground-plane waypoint in the robot frame.
After 14 updates, 287 of 300 endpoints are closer to the goal (95.7\%).
Median progress increases from $2.43$ to $9.66\,\mathrm{m}$ and median
endpoint error falls from $8.87$ to $1.26\,\mathrm{m}$. Median path
length increases from $2.60$ to $9.81\,\mathrm{m}$. The number of
endpoints within $0.5\,\mathrm{m}$ of the goal rises from 16 to 83.
Continuing from 14 to 30 updates moves 164 endpoints closer and 136
farther away, with a median paired reduction in error of $0.03\,\mathrm{m}$.
Figure~\ref{fig:qualitative_refinement} illustrates lateral waypoint updates around an obstacle.

\smallskip
To test whether the choice of route matters, we compare each refined
path with a straight path that ends equally close to the goal.
We assess clearance from $2\,\mathrm{m}$ ahead because every path
has insufficient clearance or missing map coverage closer to the robot.
Among the 278 pairs with coverage farther ahead, the modeled footprint
($0.50\,\mathrm{m}$ radius) extends beyond observed free space on
57.2\% of straight paths and 49.3\% of refined paths. This measure
includes incursions into unknown space as well as overlap with mapped
obstacles. Across these pairs, the median gain in clearance at the
tightest point is $5\,\mathrm{mm}$.

\subsection{Energy-Term Ablation}
\label{sec:energy_analysis}

Table~\ref{tab:energy_ablation} removes one term at a time from
Eq.~\eqref{eq:gear_energy}. Removing goal progress lowers mean goal
reaching from 89.0\% to 68.7\%. Without footprint clearance, goal
reaching is 89.7\%, but collisions rise from 9.3\% to 12.0\% and mean
minimum clearance falls from $1.05$ to $0.96\,\mathrm{m}$.
Clearance therefore needs to be read together with goal reaching.

\vspace{8pt}
\noindent\begin{minipage}{\columnwidth}
\centering
\footnotesize
\renewcommand{\arraystretch}{1.15}
\begin{tabular*}{\columnwidth}{@{\extracolsep{\fill}}lccc@{}}
\toprule
Training energy & $S\uparrow$ (\%) & $C\downarrow$ (\%) & $Cl\uparrow$ (m) \\
\midrule
Full energy & 89.0 & 9.3 & 1.05 \\
\midrule
Without footprint clearance ($E_{\rm clr}$) & \textbf{89.7} & 12.0 & 0.96 \\
Without goal progress ($E_{\rm goal}$) & 68.7 & \textbf{8.0} & \textbf{1.09} \\
Without retreat penalty ($E_{\rm ret}$) & 81.7 & 10.3 & 1.03 \\
Without near-field heading ($E_{\rm head}$) & 84.7 & 11.7 & 1.01 \\
Without smoothness ($E_{\rm sm}$) & 84.7 & 12.7 & 1.00 \\
\bottomrule
\end{tabular*}
\ablationtablecaption{Energy-term ablation}{Rates summarize goal reaching ($S$) and collisions ($C$) separately. Each metric is the mean of the three scenario values. Clearance is measured on collision-free trials
    within each scenario.}
\label{tab:energy_ablation}
\end{minipage}\par

\subsection{Trajectory Aggregation Ablation}
\label{sec:aggregation_ablation}

To assess the importance of aggregation, we train a policy using only
sampled initial paths, without the intermediate paths used in full
GEAR-Nav. This reduces mean goal reaching from 89.0\% to 73.7\%,
with similar collision rates and clearances
(Table~\ref{tab:aggregation_ablation}). This result highlights the
importance of using aggregation to expose the model to intermediate
paths it can encounter during refinement.

\smallskip
\noindent\begin{minipage}{\columnwidth}
\centering
\footnotesize
\renewcommand{\arraystretch}{1.15}
\begin{tabular*}{\columnwidth}{@{\extracolsep{\fill}}lccc@{}}
\toprule
Training policy & $S\uparrow$ (\%) & $C\downarrow$ (\%) & $Cl\uparrow$ (m) \\
\midrule
Full GEAR-Nav & \textbf{89.0} & 9.3 & 1.05 \\
GEAR-Nav without aggregation & 73.7 & \textbf{9.1} & \textbf{1.06} \\
\bottomrule
\end{tabular*}
\ablationtablecaption{Trajectory aggregation ablation}{Each policy is
evaluated with 14 updates per plan on 100 runs per scenario. Values are means over the three
scenarios.}
\label{tab:aggregation_ablation}
\end{minipage}

\par\smallskip
Both policies train for 57,500 optimizer steps from the same pretrained
$\pi_{0.5}$ weights. We match the training frame--goal pairs, global
batch size of 16, learning-rate schedule, and geometric energy terms
and weights. Table~\ref{tab:aggregation_ablation} and
Fig.~\ref{fig:aggregation_refinement} use the same control checkpoint.

\vspace{4pt}
On 300 held-out frame--goal pairs, both policies share one sampled
initial path per pair. In Fig.~\ref{fig:aggregation_refinement}(a),
later shared candidates are sampled from a mixture of both policies'
rollouts. Both policies update the same candidate, and we score
the proposed paths' energies offline.

\vspace{4pt}
In Fig.~\ref{fig:aggregation_refinement}(b), each policy refines its own
path for 14 updates from the shared initialization, holding the image
and goal fixed.

\clearpage
\nobalance
\subsection{When Does Intermediate-Path Supervision Help?}

Even with the camera view and goal fixed, one update may bend a path
around a bollard and the next may steer its endpoint back toward the goal.

\vspace{8pt}
For pair $i$, let $x_{i,k-1}$ be the shared path before update $k$,
$U_{\pi,i}$ one inference update by policy $\pi$ (Eq.~\eqref{eq:gear_inference}),
and $E_i(x)=E(x;y_i,\Phi_i)$ the energy in Eq.~\eqref{eq:gear_energy}.
The fraction of the $N=300$ updates that lower energy is
\begin{equation}
    \widehat p_k(\pi)=\frac{1}{N}\sum_{i=1}^{N}
    \mathbf{1}\!\left[E_i\!\left(U_{\pi,i}(x_{i,k-1})\right)
                      < E_i(x_{i,k-1})\right].
    \label{eq:shared_path_descent}
\end{equation}
\par\vspace{8pt}
\noindent\begin{minipage}{\columnwidth}
\hbox{\includegraphics[width=\linewidth]{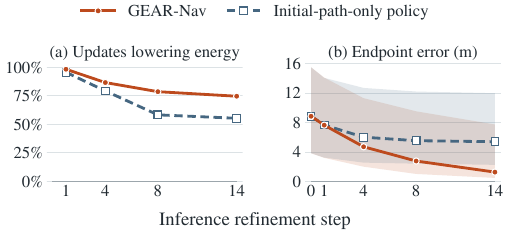}}
\nointerlineskip
\setlength{\abovecaptionskip}{3pt}
\captionof{figure}{\textbf{Effect of intermediate-path supervision across refinement steps.}
On 300 held-out frame--goal pairs, (a) both policies update the same path
and (b) each refines its own path from the shared start. Lines in (b)
show medians and shading spans the 25th--75th percentiles.}
\label{fig:aggregation_refinement}
\end{minipage}\par\vspace{12pt}
On the first update, GEAR-Nav lowers energy on 295 of 300 paths and
the initial-path-only control on 287. At update 8, the gap widens to
20.3 percentage points (236 versus 175 of 300).
A lower total energy can accompany an increase in one component,
so we also examine endpoint error over the full rollout.

\vspace{8pt}
On their own rollouts (Fig.~\ref{fig:aggregation_refinement}(b)), after one update
their median endpoint errors differ by 2\,cm (7.66 and 7.68\,m).
Between updates 8 and 14, median error falls from 2.77 to 1.26\,m for
GEAR-Nav and from 5.54 to 5.40\,m for the control. The gap emerges as
the policies revise their own plans.

\vspace{7pt}
\section{CONCLUSION}

GEAR-Nav demonstrates that geometric energy can guide a pretrained VLA
toward obstacle-aware navigation from egocentric video without robot
trajectory labels or planner-generated paths. Energy gradients teach the
action head to refine paths, distilling geometric supervision into a policy
that needs only an image and a goal at deployment.

\vspace{6pt}
Learning effective refinement requires balancing goal progress, clearance,
and path geometry in the energy. It also requires supervision on the
intermediate paths the model produces. Aggregating these paths improves
mean simulated goal reaching from 73.7\% to 89.0\%. GEAR-Nav reaches the
goal without collision in 246 of 300 simulated trials and reaches its
target without contact or safety intervention in 52 of 60 real-world trials.

\newpage
\bibliographystyle{ieeetr}

\begin{thebibliography}{10}

\bibitem{seneviratne2026vegalearningnavigationvlas}
G.~Seneviratne, Y.~Abeysinghe, J.~An, V.~Shende, R.~Kumar, and D.~Manocha, ``Vega: Learning navigation vlas from in-the-wild egocentric video with geometric trajectory supervision,'' 2026.

\bibitem{hirose2025omnivlaomnimodalvisionlanguageactionmodel}
N.~Hirose, C.~Glossop, D.~Shah, and S.~Levine, ``Omnivla: An omni-modal vision-language-action model for robot navigation,'' 2025.

\bibitem{cheng2025navilaleggedrobotvisionlanguageaction}
A.-C. Cheng, Y.~Ji, Z.~Yang, Z.~Gongye, X.~Zou, J.~Kautz, E.~Bıyık, H.~Yin, S.~Liu, and X.~Wang, ``Navila: Legged robot vision-language-action model for navigation,'' 2025.

\bibitem{liu2025citywalkerlearningembodiedurban}
X.~Liu, J.~Li, Y.~Jiang, N.~Sujay, Z.~Yang, J.~Zhang, J.~Abanes, J.~Zhang, and C.~Feng, ``Citywalker: Learning embodied urban navigation from web-scale videos,'' 2025.

\bibitem{hirose2024lelanlearninglanguageconditionednavigation}
N.~Hirose, C.~Glossop, A.~Sridhar, D.~Shah, O.~Mees, and S.~Levine, ``Lelan: Learning a language-conditioned navigation policy from in-the-wild videos,'' 2024.

\bibitem{kumar2019learningnavigationsubroutinesegocentric}
A.~Kumar, S.~Gupta, and J.~Malik, ``Learning navigation subroutines from egocentric videos,'' 2019.

\bibitem{chen2026imaginavscalableembodiednavigation}
J.~Chen, Y.~Cai, Y.~Wang, R.~Bai, Y.~Cao, J.~Li, W.-Y. Yau, and G.~Sartoretti, ``Imaginav: Scalable embodied navigation via generative visual prediction and inverse dynamics,'' 2026.

\bibitem{yang2026scalenavscalableinternetvideo}
Y.~Yang, Y.~Yu, J.~Wang, Z.~Yu, J.~Shi, K.~Zhan, R.~Hu, X.~Zhou, Y.~Liu, and S.~Peng, ``Scalenav: Scalable internet video pretraining for language-conditioned local navigation,'' 2026.

\bibitem{chomp}
N.~Ratliff, M.~Zucker, J.~A. Bagnell, and S.~Srinivasa, ``Chomp: Gradient optimization techniques for efficient motion planning,'' in {\em 2009 IEEE International Conference on Robotics and Automation}, pp.~489--494, 2009.

\bibitem{Yang_2023}
F.~Yang, C.~Wang, C.~Cadena, and M.~Hutter, ``iplanner: Imperative path planning,'' in {\em Robotics: Science and Systems XIX}, RSS2023, Robotics: Science and Systems Foundation, 2023.

\bibitem{roth2024viplannervisualsemanticimperative}
P.~Roth, J.~Nubert, F.~Yang, M.~Mittal, and M.~Hutter, ``Viplanner: Visual semantic imperative learning for local navigation,'' 2024.

\bibitem{yopo}
J.~Lu, X.~Zhang, H.~Shen, L.~Xu, and B.~Tian, ``You only plan once: A learning-based one-stage planner with guidance learning,'' {\em IEEE Robotics and Automation Letters}, vol.~9, no.~7, pp.~6083--6090, 2024.

\bibitem{Liu_2024}
Y.~Liu, Y.~Wang, and G.~Li, ``Somtp: A self-supervised learning-based optimizer for mpc-based safe trajectory planning problems in robotics,'' {\em IEEE Robotics and Automation Letters}, vol.~9, p.~9247–9254, Nov. 2024.

\bibitem{andrychowicz2016learninglearngradientdescent}
M.~Andrychowicz, M.~Denil, S.~Gomez, M.~W. Hoffman, D.~Pfau, T.~Schaul, B.~Shillingford, and N.~de~Freitas, ``Learning to learn by gradient descent by gradient descent,'' 2016.

\bibitem{chi2024diffusionpolicyvisuomotorpolicy}
C.~Chi, Z.~Xu, S.~Feng, E.~Cousineau, Y.~Du, B.~Burchfiel, R.~Tedrake, and S.~Song, ``Diffusion policy: Visuomotor policy learning via action diffusion,'' 2024.

\bibitem{black2026pi0visionlanguageactionflowmodel}
K.~Black, N.~Brown, D.~Driess, A.~Esmail, M.~Equi, C.~Finn, N.~Fusai, L.~Groom, K.~Hausman, B.~Ichter, S.~Jakubczak, T.~Jones, L.~Ke, S.~Levine, A.~Li-Bell, M.~Mothukuri, S.~Nair, K.~Pertsch, L.~X. Shi, J.~Tanner, Q.~Vuong, A.~Walling, H.~Wang, and U.~Zhilinsky, ``$\pi_0$: A vision-language-action flow model for general robot control,'' 2026.

\bibitem{lipman2023flowmatchinggenerativemodeling}
Y.~Lipman, R.~T.~Q. Chen, H.~Ben-Hamu, M.~Nickel, and M.~Le, ``Flow matching for generative modeling,'' 2023.

\bibitem{carvalho2024motionplanningdiffusionlearning}
J.~Carvalho, A.~T. Le, M.~Baierl, D.~Koert, and J.~Peters, ``Motion planning diffusion: Learning and planning of robot motions with diffusion models,'' 2024.

\bibitem{an2026navcmpocriticguidedmeanflowpolicy}
J.~An, Y.~Wu, X.~Liu, Y.~Zhou, Y.~Wu, X.~Guan, Y.~Wang, and G.~Li, ``Navcmpo: Critic-guided meanflow policy optimization for adaptive navigation,'' 2026.

\bibitem{ross2011reductionimitationlearningstructured}
S.~Ross, G.~J. Gordon, and J.~A. Bagnell, ``A reduction of imitation learning and structured prediction to no-regret online learning,'' 2011.

\bibitem{tordesillas2023deeppantherlearningbasedperceptionawaretrajectory}
J.~Tordesillas and J.~P. How, ``Deep-panther: Learning-based perception-aware trajectory planner in dynamic environments,'' 2023.

\bibitem{wei2026navolnavigationpolicyonline}
X.~Wei, C.~Gu, and L.~Zhang, ``Navol: Navigation policy with online imitation learning,'' 2026.

\bibitem{intelligence2025pi05visionlanguageactionmodelopenworld}
P.~Intelligence, K.~Black, N.~Brown, J.~Darpinian, K.~Dhabalia, D.~Driess, A.~Esmail, M.~Equi, C.~Finn, N.~Fusai, M.~Y. Galliker, D.~Ghosh, L.~Groom, K.~Hausman, B.~Ichter, S.~Jakubczak, T.~Jones, L.~Ke, D.~LeBlanc, S.~Levine, A.~Li-Bell, M.~Mothukuri, S.~Nair, K.~Pertsch, A.~Z. Ren, L.~X. Shi, L.~Smith, J.~T. Springenberg, K.~Stachowicz, J.~Tanner, Q.~Vuong, H.~Walke, A.~Walling, H.~Wang, L.~Yu, and U.~Zhilinsky, ``$\pi_{0.5}$: a vision-language-action model with open-world generalization,'' 2025.

\bibitem{huang2026ticvlathinkincontrolvisionlanguageactionmodel}
Z.~Huang, Y.~Zhang, J.~Liu, R.~Song, C.~Tang, and J.~Ma, ``Tic-vla: A think-in-control vision-language-action model for robot navigation in dynamic environments,'' 2026.

\end{thebibliography}
\begingroup\renewcommand{\footnotesize}{\fontsize{8}{8.4}\selectfont}
\endgroup\par\medskip{\footnotesize This work has been submitted to the IEEE for possible publication. Copyright may be transferred without notice, after which this version may no longer be accessible.\par}

\ifincludesupplementary
  \clearpage
  \nobalance
  \onecolumn
\fi

\end{document}